\documentclass[10pt,letterpaper]{article}
\pdfoutput=1
\usepackage{arxiv}

\usepackage[T1]{fontenc}
\usepackage[utf8]{inputenc}
\usepackage{microtype}
\usepackage{amsmath,amssymb}
\usepackage{booktabs,longtable,tabularx,array}
\usepackage{graphicx}
\usepackage[table]{xcolor}
\usepackage{caption}
\usepackage{enumitem}
\usepackage{placeins}
\usepackage{xurl}
\usepackage[numbers,sort&compress]{natbib}
\usepackage[hyperfootnotes=false,pdfencoding=auto]{hyperref}

\hypersetup{
  colorlinks=true,
  linkcolor=blue!45!black,
  citecolor=blue!45!black,
  urlcolor=blue!45!black,
  pdftitle={CTLR-Bench: Evaluating Large Language Models Across Clinical Trial Lifecycle Research},
  pdfauthor={Jun Zhao, Mouxiao Bian, Jiayuan Chen, Gaopeng Wang, Lu Lu, Yun Zhong, Wenrao Pang, Chuchu Jiang, Jinru Ding, Jie Xu}
}
\DeclareCaptionLabelSeparator{pipe}{~$|$~}
\renewcommand{\figurename}{Fig.}
\setlist{topsep=3pt,partopsep=0pt,itemsep=2pt,parsep=0pt,leftmargin=*}

\newcommand{\benchmark}{CTLR-Bench}
\newcommand{\na}{\textemdash}
\newcolumntype{Y}{>{\raggedright\arraybackslash}X}

\title{CTLR-Bench: Evaluating Large Language Models Across Clinical Trial Lifecycle Research}
\renewcommand{\shorttitle}{\small CTLR-Bench}
\author{%
  {\normalsize\bfseries Jun Zhao$^{1,\dagger}$, Mouxiao Bian$^{1,\dagger}$, Jiayuan Chen$^{1,\dagger}$, Gaopeng Wang$^{1}$, Lu Lu$^{1}$,}\\[2pt]
  {\normalsize\bfseries Yun Zhong$^{1}$, Wenrao Pang$^{1}$, Chuchu Jiang$^{1}$, Jinru Ding$^{1,\ast}$ \& Jie Xu$^{1,\ast}$}\\[5pt]
  {\mdseries\small $^{1}$Shanghai Artificial Intelligence Laboratory, Shanghai, China.}\\[2pt]
  {\mdseries\footnotesize $^{\dagger}$These authors contributed equally: Jun Zhao, Mouxiao Bian, Jiayuan Chen.}\\
  {\mdseries\footnotesize $^{\ast}$Corresponding authors: Jie Xu (\texttt{xujie@pjlab.org.cn}); Jinru Ding (\texttt{dingjinru@pjlab.org.cn}).}%
}
\date{}

\begin{document}
\maketitle
\vspace{-12pt}

\begin{abstract}
\noindent Large language models perform strongly on isolated biomedical tasks, but existing benchmarks cover task subsets without jointly assessing operational, regulatory, statistical, and reporting judgments across clinical trial workflows. Here we introduce \benchmark{}, an activity-centered benchmark for clinical trial lifecycle research. First, we establish a three-phase taxonomy covering pre-trial design, in-trial monitoring, and post-trial reporting across nine task groups with explicit input--output boundaries and diagnostic metrics. Second, we construct a 1,350-item English benchmark pairing 900 standardized structured items with 450 specialist-authored, multi-expert-reviewed open-ended audits of regulatory compliance, statistical design, and endpoint reporting. Third, we develop expert-reviewed item rubrics iteratively repaired through closed-loop auditing to grade conclusions and supporting reasoning. Evaluating frontier and domain-specialized models shows sharp ranking reversals across stages and formats, while diagnostic metrics isolate operational prediction errors and open-ended audits find much lower scores on protocol-deviation review. \benchmark{} supports task-specific model selection and targeted human oversight.
\end{abstract}

\setlength{\textfloatsep}{14pt plus 1pt minus 2pt}
\section*{Introduction}
\addcontentsline{toc}{section}{Introduction}
\label{sec:introduction}

Large language models (LLMs) are increasingly explored across clinical trial research, spanning literature search and screening, protocol design, operational risk forecasting, preclinical evidence interpretation, regulatory compliance auditing, and verification of published outcomes. Even work centered on a single clinical trial concept, such as study endpoints, calls for fundamentally distinct capabilities: choosing what a trial should measure, predicting whether a trial will meet a specified endpoint, and auditing whether a publication faithfully reports the measurement instrument, schedule, and safety designation recorded in a public registry draw on different inputs and judgments. Research teams considering LLM assistance therefore need evaluations that span diverse activities across the clinical trial lifecycle rather than isolated subtasks.

Strong performance on individual biomedical tasks provides limited visibility into capability across clinical trial research activities because of three limitations in existing evaluations:
\begin{enumerate}
  \item \textbf{Fragmented cross-stage comparability.} Many benchmarks examine specific activities (such as eligibility extraction, baseline-variable selection, risk forecasting, or specified-endpoint prediction) under separate schemas, scoring rules, and model cohorts~\citep{chia2020,ctbench2025,trialbench2025,ctopen2026}, which complicates direct comparison of how relative model strength shifts across trial activities.
  \item \textbf{Limited joint coverage of specialist open-ended review.} Standardized benchmarks focus primarily on structured extraction, prediction, or closed-ended selection, rarely pairing them with open-ended audits of regulatory conduct, adaptive statistical rules, and paired registry--publication records.
  \item \textbf{Single summary metrics and fixed pre-specified scoring rubrics.} Overall accuracy can mask critical prediction errors such as missed early terminations or extra toxicity labels, whereas pre-specified rubrics in open-ended review may not fully cover diverse equivalent phrasings and complex deduction boundaries, which affects evaluation of review conclusions and justifications.
\end{enumerate}

Recent benchmarks and auditing workflows have broadened parts of this pipeline: TrialPanorama spans search, screening, protocol design, synthesis, and trial completion~\citep{trialpanorama2025}; TrialAtlasBench evaluates protocol deficiency detection~\citep{trialatlas2026}; PharmaBench grades simulated drug-development assignments~\citep{pharmabench2026}; and RegCheck and NLI4CT advance outcome-misreporting detection and evidence-grounded trial inference~\citep{regcheck2026,nli4ct2023}. However, these efforts differ in input boundaries and scoring rules, and do not evaluate a common model cohort across structured operational, retrieval, synthesis, and biomedical tasks alongside specialist regulatory, statistical-design, and endpoint reporting audits within a unified diagnostic framework.

\begin{figure}[!t]
\centering
\includegraphics[width=.965\linewidth]{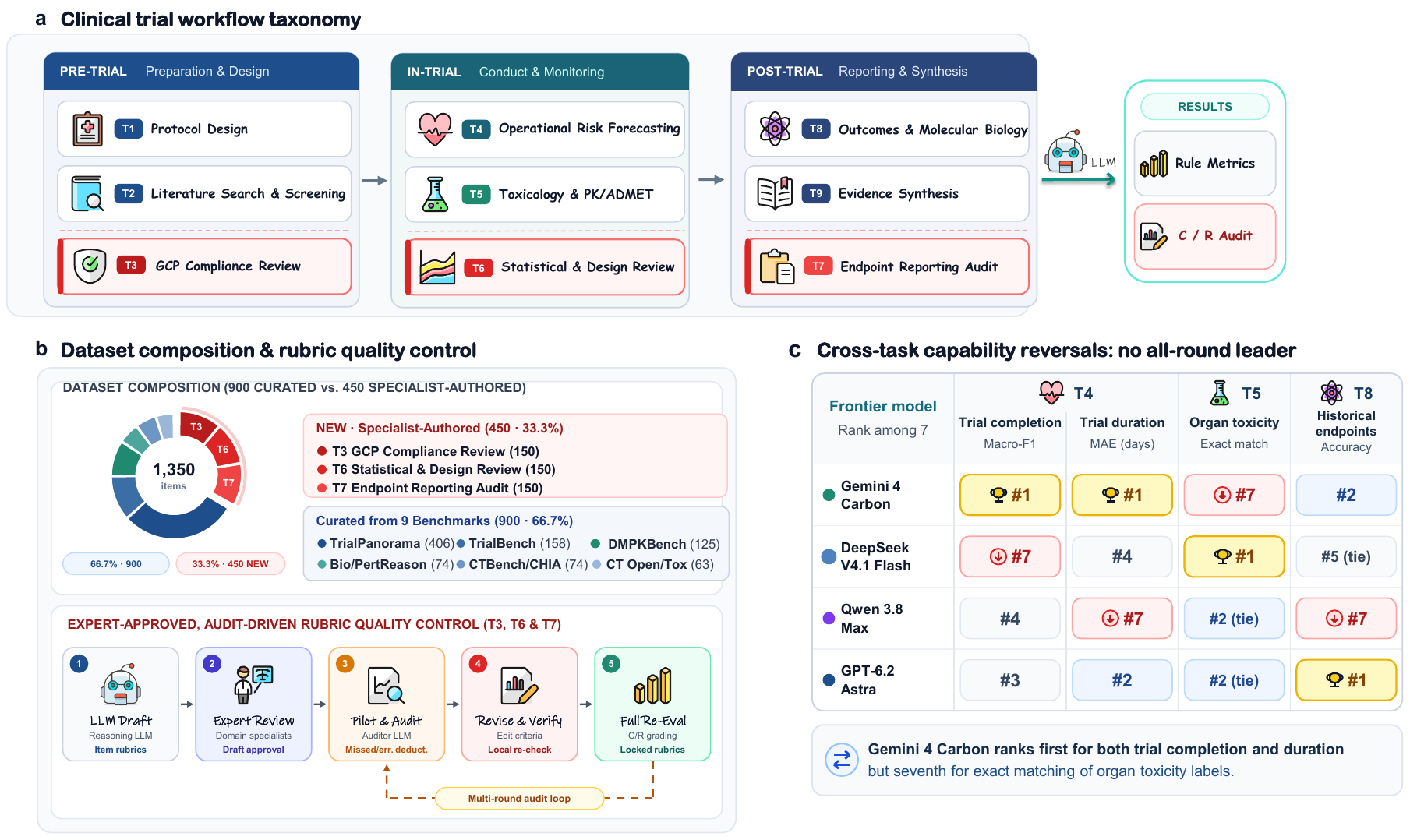}
\vspace{-6pt}
\caption{\textbf{Overview of \benchmark{}.} \textbf{a}, We compare nine LLMs across three phases of clinical trial research. The 1,350 items span six curated task groups and three specialist review groups (T3, T6, T7). \textbf{b}, Dataset composition and audit-driven rubric quality control (Methods). \textbf{c}, Competition ranks for four of seven frontier models on trial completion and duration (T4), organ toxicity (T5), and historical endpoints (T8). Icons: Streamline (CC BY 4.0).}
\label{fig:benchmark-overview}
\vspace{-6pt}
\end{figure}

Here we introduce the Clinical Trial Lifecycle Research Benchmark (\benchmark{}), an activity-centered evaluation framework for clinical trial research (Fig.~\ref{fig:benchmark-overview}). Spanning pre-trial, in-trial, and post-trial research across nine task groups (T1--T9), \benchmark{} pairs standardized structured tasks with specialist-authored, multi-expert-reviewed open-ended audits in GCP compliance (T3), statistical and design review (T6), and endpoint reporting (T7). Rather than collapsing heterogeneous activities into one composite score, \benchmark{} combines multi-metric diagnostics on structured tasks with expert-reviewed, iteratively repaired item rubrics on open-ended audits that assess both deliverable correctness ($C$) and supporting reasoning ($R$; Methods). We evaluate seven frontier LLMs and two open-weight 7B--8B models specialized for clinical trials. The study has three main contributions:
\begin{enumerate}
  \item \textbf{Three-phase clinical trial taxonomy and multi-metric diagnostic protocol.} A lifecycle evaluation framework spanning nine task groups (T1--T9) with explicit input--output boundaries and multi-metric diagnostic protocols that isolate critical prediction errors hidden by aggregate accuracy.
  \item \textbf{A 1,350-item benchmark uniting curated tasks and specialist open-ended review.} Nine hundred standardized items from nine upstream datasets paired with 450 specialist-authored, multi-specialist-reviewed open-ended audits constructed from public trial records and regulatory provisions (T3), statistical and adaptive design materials (T6), and paired registry--publication records (T7).
  \item \textbf{Expert-reviewed, closed-loop repaired open-ended rubrics and cross-stage capability diagnosis.} A case-level open-ended review workflow that combines domain-specialist approval of draft item rubrics with closed-loop auditing of grading records to repair boundary criteria while grading deliverable correctness ($C$) and supporting reasoning ($R$) under dominant-error score ceilings, and that identifies capability reversals across trial stages and task formats alongside score drops on protocol-deviation review.
\end{enumerate}

\setlist[itemize]{before={\interlinepenalty=10000\relax}}
\section*{Results}
\addcontentsline{toc}{section}{Results}
\label{sec:results}

\subsection*{Overview of the \benchmark{} framework and task suite}
\label{sec:overview-results}

\begin{figure}[!htbp]
\centering
\includegraphics[width=\linewidth]{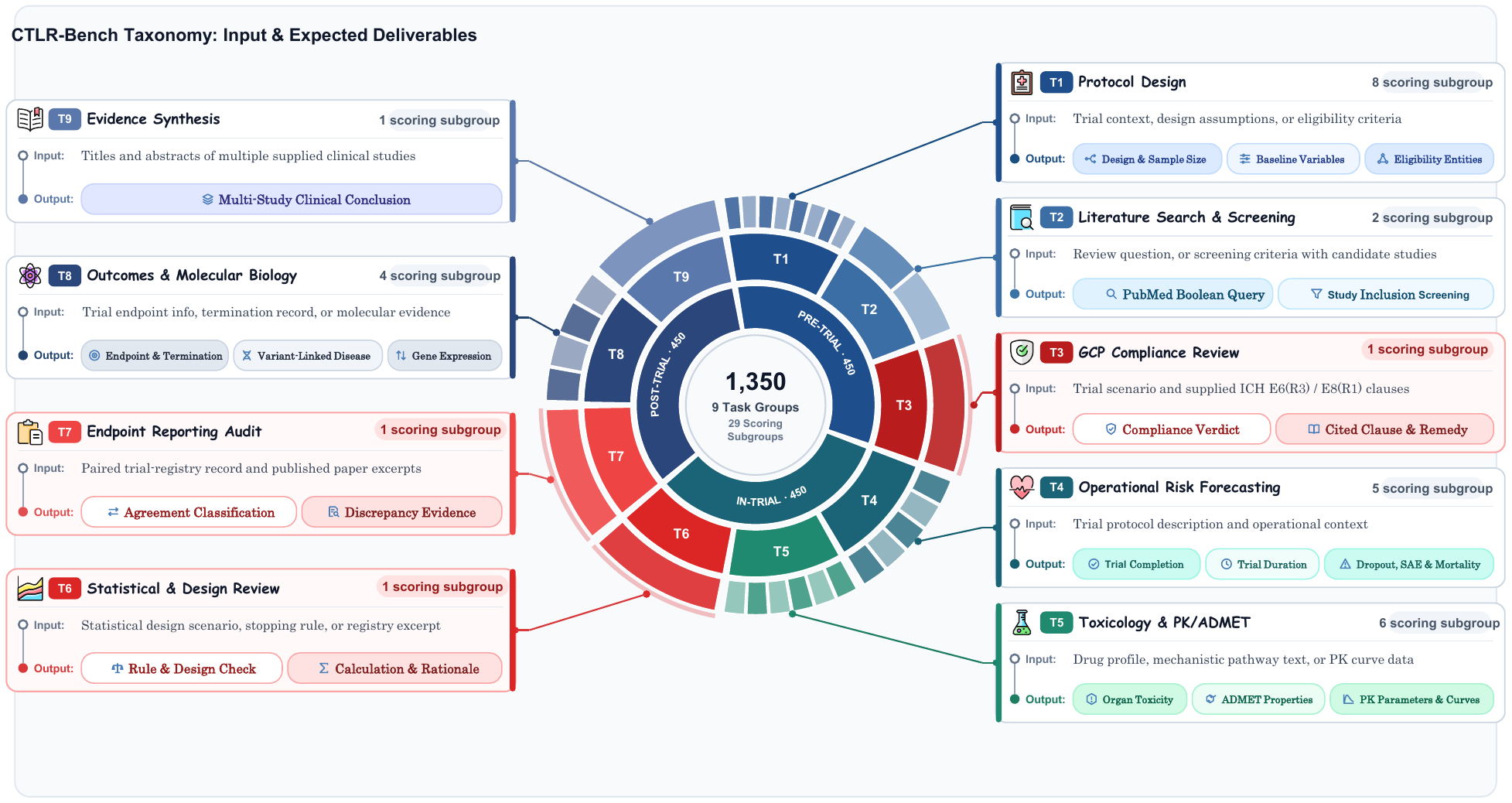}
\vspace{-5pt}
\caption{\textbf{Task structure and input--output boundaries across \benchmark{}.} The sunburst maps three clinical trial phases (450 items each), nine balanced task groups (150 items each), and 29 scoring subgroups sized by item count; outer cards specify model-visible materials provided (\textbf{Input}) and expected deliverable categories (\textbf{Output}) for standardized (blue/teal) and open-ended specialist review (red) groups. Icons: Streamline (CC BY 4.0).}
\label{fig:task-groups}
\vspace{-4pt}
\end{figure}

\benchmark{} organizes 1,350 evaluation items across three balanced clinical trial phases: pre-trial preparation and design (T1--T3), in-trial conduct and monitoring (T4--T6), and post-trial reporting and synthesis (T7--T9), with 450 items per phase, 150 items per task group, and 29 scoring subgroups overall (Fig.~\ref{fig:task-groups}). Within each phase, two standardized groups curated from nine upstream datasets (900 items total; Extended Data Tables~\ref{edtab:dataset-sources} and~\ref{edtab:clinical-profile}) pair with one specialist-authored, multi-specialist-reviewed open-ended review group (450 items total): GCP compliance review (T3), statistical and design review (T6), and endpoint reporting audit (T7). Extended Data Table~\ref{edtab:benchmark-comparison} maps related medical and clinical trial benchmarks onto T1--T9, and Extended Data Fig.~\ref{edfig:task-examples} illustrates supplied materials, requested deliverables, and item-rubric scoring criteria across T3, T6, and T7.

\subsection*{Cross-task capability reversals across frontier and domain-tuned models}
\label{sec:main-results}

\begin{figure}[!t]
\centering
\includegraphics[width=\linewidth]{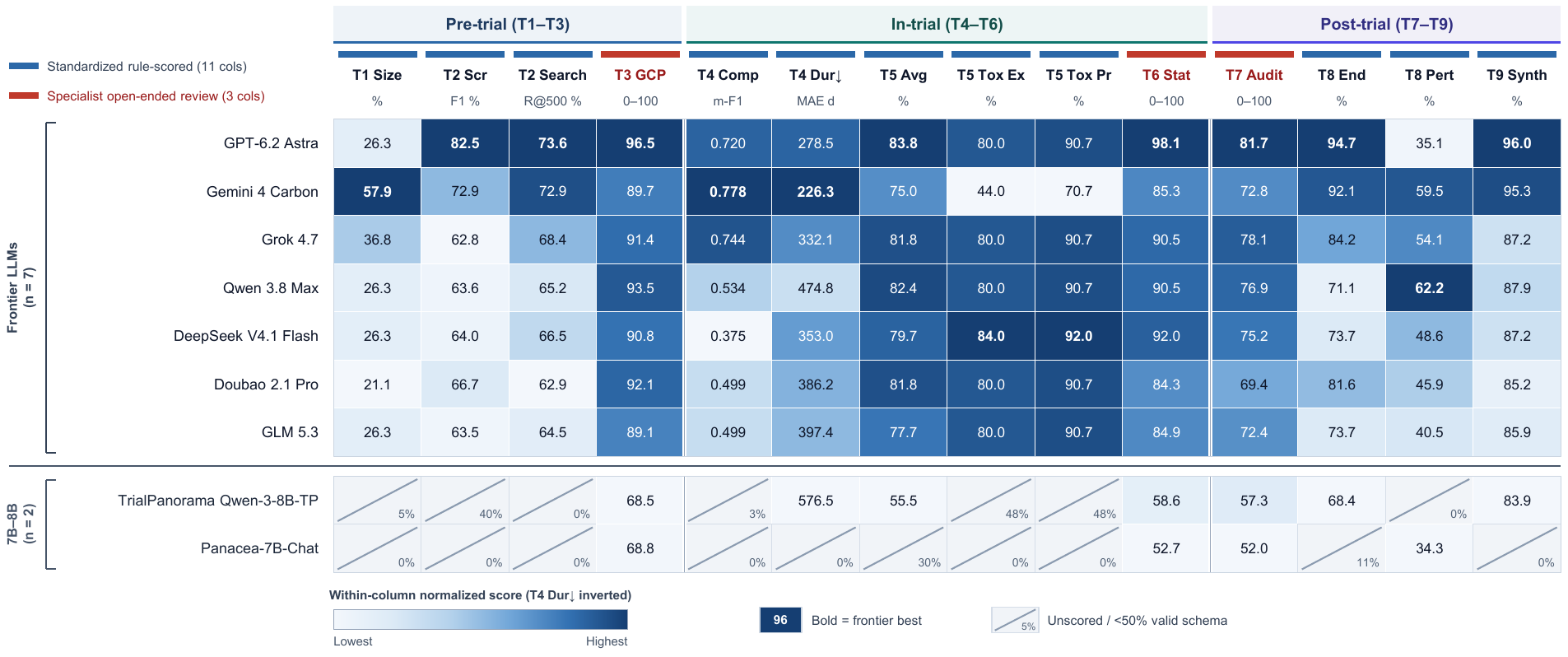}
\vspace{-4pt}
\caption{\textbf{Full-workflow performance across all nine task groups (T1--T9) for nine models.} Fourteen representative metrics across pre-trial, in-trial, and post-trial phases combine eleven standardized rule-scored columns (blue bars; including pooled six-subgroup accuracy, labeled \emph{T5 Avg}, and diagnostic toxicity-set precision, labeled \emph{T5 Tox Pr}) with three specialist open-ended review columns (red bars; common scorable items: T3 $n=142$, T6 $n=140$, T7 $n=144$). Frontier LLMs are ordered by mean rank across the thirteen task metrics (excluding diagnostic toxicity-set precision; tied values receive average ranks). Shading encodes within-column min--max normalized performance (with lower MAE indicating better T4 duration predictions); boldface indicates the best result among the seven frontier models in each column. For 7B--8B baselines, unscored structured cells and cells with $<50\%$ valid schema parsing are diagonally slashed (showing parse rates where $<50\%$), and remaining structured cells report scores on model-specific scorable items (valid parsed responses plus repetitive-loop stops assigned zero credit). The primary judge (\texttt{GPT-6.1~Sol}) is excluded.}
\label{fig:main-results-heatmap}
\vspace{-4pt}
\end{figure}

Across the nine models evaluated on \benchmark{} (seven frontier LLMs and two 7B--8B baselines; Supplementary Table~\ref{tab:model-setup}), relative model rankings shifted substantially across clinical trial activities (Fig.~\ref{fig:main-results-heatmap}). While several small single-choice subgroups averaged above 90\% accuracy among the seven frontier models (all 29 subgroups appear in Supplementary Table~\ref{tab:all-29-subgroups}), representative metrics spanning T1--T9 showed distinct specialization profiles across the cohort:
\begin{itemize}
  \item \textbf{GPT-6.2 Astra} attained the top mean rank across the thirteen workflow metrics in Fig.~\ref{fig:main-results-heatmap}, leading PubMed search recall at 500 records and study screening (T2), all three open-ended specialist audits (T3, T6, and T7), the six-subgroup T5 aggregate (83.8\%), historical endpoints (T8, 94.7\%), and evidence synthesis (T9, 96.0\%), while placing last among frontier models on cellular perturbation direction (T8, 35.1\%).
  \item \textbf{Gemini~4 Carbon} led quantitative and operational forecasting, including sample-size estimation (T1, 57.9\%), trial completion (T4, 0.778 macro-F1), and duration forecasting (T4, 226.3~days MAE), while ranking last on exact toxicity-set prediction (T5, 44.0\%) and trailing top peers across T3, T6, and T7 specialist review.
  \item \textbf{Opposing strengths across peers:} Qwen~3.8 Max led cellular perturbation (T8, 62.2\%) and placed second on T3 compliance review (93.5) despite finishing last among frontier models on historical endpoints (T8, 71.1\%) and trial duration (474.8~days MAE). Conversely, DeepSeek V4.1 Flash led frontier models on exact toxicity-set match (T5, 84.0\%) and placed second on T6 statistical review (92.0) while finishing last on T4 trial completion (0.375 macro-F1). Similarly, Doubao~2.1 Pro scored 92.1 on T3 compliance review while ranking last among frontier peers on endpoint reporting audit (T7, 69.4).
\end{itemize}

\subsection*{Aggregate accuracy masks three distinct error patterns in rule-scored tasks}
\label{sec:endpoint-reversal}

\begin{figure}[!htbp]
\centering
\includegraphics[width=0.92\linewidth]{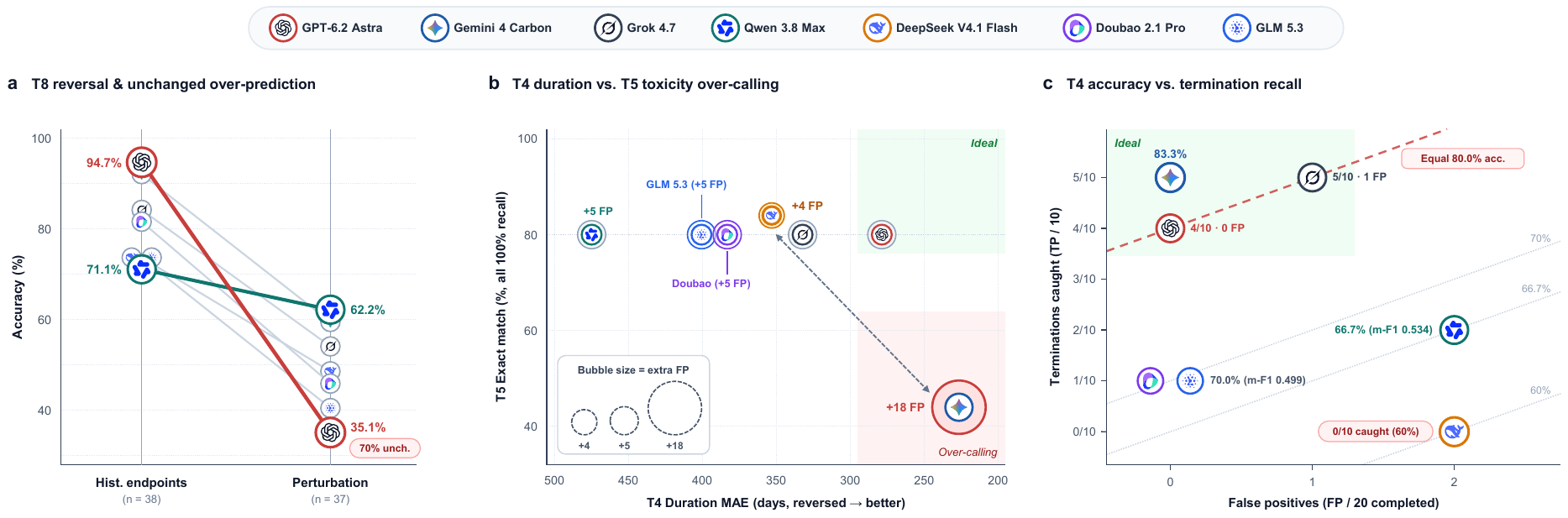}
\vspace{-6pt}
\caption{\textbf{Rule-scored reversals and multi-metric diagnostics across seven frontier models.} Icons identify model families (top legend). \textbf{a}, T8 historical endpoint ($n=38$) versus cellular perturbation ($n=37$) accuracy. \textbf{b}, T4 duration MAE ($n=30$, reversed $x$-axis) versus T5 exact toxicity-set match ($n=25$, all 100\% recall); bubble area scales with extra false-positive toxicity labels. \textbf{c}, T4 early-termination detections versus false positives ($n=30$; 20 completed, 10 terminated), with diagonal iso-accuracy contours (tied markers for Doubao~2.1 Pro and GLM~5.3 at 0~FP, 1/10 caught are horizontally offset for visibility).}
\label{fig:cross-task-reversals}
\vspace{-6pt}
\end{figure}

Relative model rankings reversed even within the same trial phase, and aggregate accuracy alone obscures how errors arise. Across all seven frontier models, deterministic rule-scored diagnostics isolated three distinct error patterns independent of any LLM judge (Fig.~\ref{fig:cross-task-reversals}; full breakdown in Extended Data Table~\ref{edtab:rule-diagnostics}):
\begin{enumerate}
  \item \textbf{Over-prediction of no change (Fig.~\ref{fig:cross-task-reversals}a).} Even within the same post-trial group (T8), GPT-6.2 Astra outperformed Qwen~3.8 Max on historical endpoint attainment (94.7\% vs.\ 71.1\%, exact McNemar $p = 0.0117$)~\citep{ctopen2026} while falling behind on three-class cellular perturbation gene-expression direction (\texttt{up}, \texttt{down}, or \texttt{unchanged}; 35.1\% vs.\ 62.2\%, $p = 0.0309$)~\citep{pertreason2026}. Item-level error inspection showed that Astra predicted \texttt{unchanged} on 70.3\% of perturbation items (26/37) and missed all six upregulated cases (0/6).
  \item \textbf{False-positive label over-calling (Fig.~\ref{fig:cross-task-reversals}b).} Gemini~4 Carbon outperformed DeepSeek V4.1 Flash on T4 trial duration forecasting (MAE 226.3 vs.\ 353.0~days, Wilcoxon $p = 0.0125$) while ranking last on T5 multi-label organ-toxicity prediction (44.0\% vs.\ 84.0\% exact set match, requiring zero missed or extra organ labels, exact McNemar $p = 0.0129$)~\citep{toxreason2026}. Separating recall from precision pinpointed the source of exact-match errors: given the supplied mechanistic pathway context, all seven frontier models identified every true toxicity label (100.0\% set recall), so Carbon lost credit solely by adding extra false-positive labels (70.7\% set precision; 18 extra labels vs.\ 4 for Flash and 5 each for the remaining five models).
  \item \textbf{Low early-termination recall masked by overall accuracy (Fig.~\ref{fig:cross-task-reversals}c).} On T4 trial completion (20 completed, 10 terminated early), majority-class predictions produced moderate overall accuracy while missing most early terminations: for example, Doubao~2.1 Pro achieved 70.0\% accuracy despite detecting only one of ten early terminations (0.499 macro-F1), whereas Gemini~4 Carbon detected half of all early terminations with zero false positives (83.3\% accuracy, 0.778 macro-F1; Extended Data Table~\ref{edtab:rule-diagnostics}).
\end{enumerate}

\subsection*{Ranking reversals and protocol-deviation performance in open-ended review}
\label{sec:open-review-results}

\begin{figure}[!t]
\centering
\includegraphics[width=\linewidth]{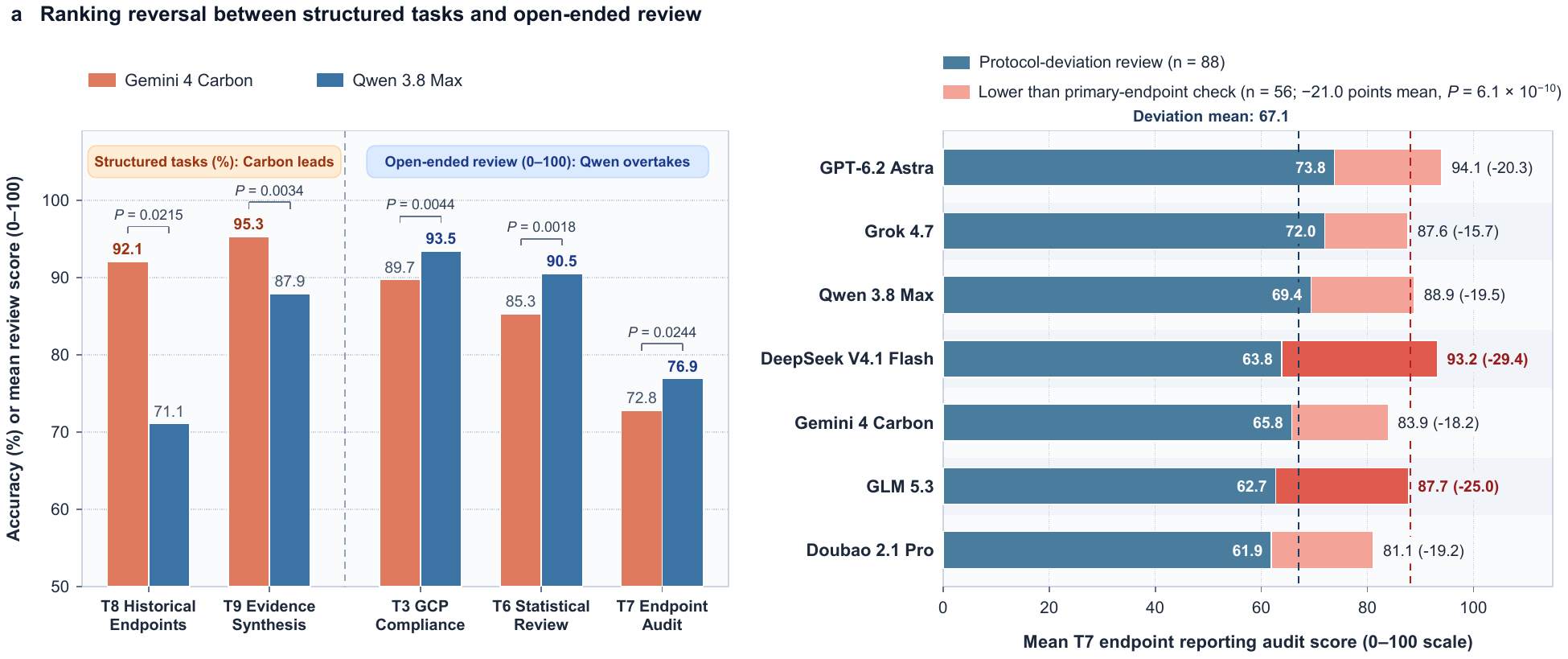}
\vspace{-4pt}
\caption{\textbf{Ranking reversal from structured tasks to open-ended specialist review and T7 subtask score differences.} \textbf{a}, Ranking reversal between Gemini~4 Carbon and Qwen~3.8 Max across two post-trial structured tasks (T8 historical endpoints $n=38$, T9 evidence synthesis $n=149$; accuracy \%) and three open-ended specialist audits (T3 $n=142$, T6 $n=140$, T7 $n=144$; mean 0--100 score), with brackets showing two-sided paired $p$-values (exact McNemar test on T8 and T9; Wilcoxon signed-rank test on T3, T6, and T7). \textbf{b} (right panel), Mean scores across the seven frontier models on T7 protocol-deviation review ($n=88$) versus primary-endpoint correspondence ($n=56$) under the shared $8C+12R$ weighting (parentheses denote differences computed prior to rounding; two-sided Mann--Whitney $U$ test, $p = 6.1\times 10^{-10}$).}
\label{fig:open-review-diagnostics}
\vspace{-4pt}
\end{figure}

High rankings on structured tasks did not carry over consistently to open-ended specialist review (Fig.~\ref{fig:main-results-heatmap}, Table~\ref{tab:open-review-results}, and Fig.~\ref{fig:open-review-diagnostics}a). For example, Gemini~4 Carbon led Qwen~3.8 Max on T8 historical endpoints (92.1\% vs.\ 71.1\%, McNemar $p = 0.0215$) and T9 evidence synthesis (95.3\% vs.\ 87.9\%, $p = 0.0034$). By contrast, Qwen~3.8 Max outperformed Carbon across all three open-ended audits: T3 (93.45 vs.\ 89.72, Wilcoxon $p = 0.0044$), T6 (90.51 vs.\ 85.31, $p = 0.0018$), and T7 (76.94 vs.\ 72.83, $p = 0.0244$). DeepSeek V4.1 Flash and Grok~4.7 similarly scored lower than Carbon on T8 historical endpoints and T9 evidence synthesis while outperforming Carbon on both T6 and T7 (Table~\ref{tab:open-review-results} and Fig.~\ref{fig:open-review-diagnostics}a).

Across the three open-ended audits, all seven frontier models scored lower overall on T7 endpoint reporting audit (mean 75.23) than on T3 GCP compliance review (mean 91.87) and T6 statistical and design review (mean 89.38; Table~\ref{tab:open-review-results}). To pinpoint the source of lower T7 scores, we stratified T7 items by audit category under the shared $8C+12R$ scoring protocol. The seven frontier models maintained a mean score of 88.08 on primary-endpoint correspondence items ($n=56$). By contrast, protocol-deviation review items ($n=88$) involving omitted time windows, dropped composite components, or altered measurement definitions averaged 67.05 (21.0~points lower on average, two-sided Mann--Whitney $U$ test, $p = 6.1\times 10^{-10}$; Table~\ref{tab:open-review-results} and Fig.~\ref{fig:open-review-diagnostics}b).

\begin{table}[!htbp]
\centering
\caption{\textbf{Open-ended specialist review performance across nine models.} Scores reflect common scorable items graded under the \texttt{GPT-6.1~Sol} (\texttt{max} reasoning) rubric protocol (Methods). Models are ordered by T7 score within each tier. T3, T6, and T7 show mean scores (0--100) and mean deliverable and reasoning grades ($C/R$, 0--5 each). The last two columns break down T7 by audit category.}
\label{tab:open-review-results}
\footnotesize
\setlength{\tabcolsep}{4pt}
\renewcommand{\arraystretch}{1.10}
\begin{tabular*}{\linewidth}{@{\extracolsep{\fill}}lccccc@{}}
\toprule
 & \multicolumn{3}{c}{Open-ended audit score ($C/R$)} & \multicolumn{2}{c}{T7 score by audit category} \\
\cmidrule(lr){2-4}\cmidrule(l){5-6}
Model & T3 GCP & T6 Statistical & T7 Overall & Primary endpoint & Protocol deviation \\[-1.5pt]
 & ($n=142$) & ($n=140$) & ($n=144$) & ($n=56$) & ($n=88$) \\
\midrule
\multicolumn{6}{@{}l}{\textit{Frontier LLMs (7 models)}} \\
GPT-6.2 Astra & \textbf{96.55} (4.83/4.82) & \textbf{98.06} (4.90/4.91) & \textbf{81.69} (3.89/4.22) & \textbf{94.07} & \textbf{73.82} \\
Grok 4.7 & 91.41 (4.59/4.55) & 90.51 (4.53/4.52) & 78.06 (3.82/3.96) & 87.64 & 71.95 \\
Qwen 3.8 Max & 93.45 (4.70/4.65) & 90.51 (4.51/4.54) & 76.94 (3.83/3.86) & 88.86 & 69.36 \\
DeepSeek V4.1 Flash & 90.77 (4.59/4.49) & 92.03 (4.61/4.59) & 75.25 (3.77/3.76) & 93.21 & 63.82 \\
Gemini 4 Carbon & 89.72 (4.56/4.41) & 85.31 (4.30/4.21) & 72.83 (3.65/3.64) & 83.93 & 65.77 \\
GLM 5.3 & 89.08 (4.59/4.32) & 84.94 (4.31/4.16) & 72.44 (3.62/3.62) & 87.71 & 62.73 \\
Doubao 2.1 Pro & 92.11 (4.63/4.58) & 84.31 (4.25/4.16) & 69.39 (3.57/3.40) & 81.14 & 61.91 \\
\textit{7-frontier mean} & \textit{91.87 (4.64/4.54)} & \textit{89.38 (4.49/4.44)} & \textit{75.23 (3.73/3.78)} & \textit{88.08} & \textit{67.05} \\
\midrule
\multicolumn{6}{@{}l}{\textit{Open-weight 7B--8B baselines specialized for clinical trials (2 models)}} \\
TrialPanorama Qwen-3-8B-TP & 68.45 (3.87/2.97) & 58.57 (2.99/2.84) & 57.31 (3.01/2.77) & 64.29 & 52.86 \\
Panacea-7B-Chat & 68.80 (3.73/3.15) & 52.69 (2.66/2.60) & 52.03 (2.62/2.59) & 56.36 & 49.27 \\
\midrule
9-model mean & 86.71 (4.46/4.21) & 81.88 (4.12/4.06) & 70.66 (3.53/3.54) & 81.91 & 63.50 \\
\bottomrule
\end{tabular*}
\end{table}

Across deliverable ($C$) and supporting reasoning ($R$) grades (Table~\ref{tab:open-review-results}), 89.4\% of frontier-model responses on T6 statistical and design review received identical integer grades for conclusion and reasoning, including 61.1\% with full credit on both dimensions. On T3 GCP compliance review, mean deliverable grades were slightly higher than mean reasoning grades across the seven frontier models (4.64 vs.\ 4.54 on average), where accurate compliance verdicts accompanied incomplete clause citations or omitted governing conditions (illustrative open-ended failure cases in Extended Data Fig.~\ref{edfig:task-examples}).

\setlist[itemize]{before={}}
\section*{Discussion}
\addcontentsline{toc}{section}{Discussion}
\label{sec:discussion}

\benchmark{} indicates that applying LLMs across clinical trial research benefits from task-specific model selection and targeted specialist review, rather than reliance on single-stage clinical trial evaluations or aggregate task accuracy alone. Models ranking near the top when synthesizing supplied abstracts (T9), forecasting trial duration (T4), or predicting historical specified endpoints (T8) can still lag substantially when checking site conduct against regulatory provisions (T3), auditing adaptive trigger logic (T6), or reconciling registered and published endpoints (T7). Evaluating structured and open-ended tasks side by side surfaces cross-stage capability reversals missed when stages or task formats are assessed in isolation, helping teams separate tasks suited to model assistance from judgments warranting close specialist verification.

For practical application, aggregate scores can conceal critical task-specific errors across both structured and open-ended tasks. Pairing overall or exact-set accuracy with termination recall and set precision separates missed early terminations on T4 from false-positive toxicity over-calling on T5. On T7 endpoint reporting audit, all seven frontier models scored lower on protocol-deviation review than on primary-endpoint correspondence (21.0~points lower on average). Individual failure cases show that thorough discrepancy extraction does not guarantee an accurate consistency classification (Extended Data Fig.~\ref{edfig:task-examples}a), just as plausible verbal explanations in statistical review can accompany sign-flipped equations or misstated stopping guarantees (Extended Data Fig.~\ref{edfig:task-examples}b). Human reviewers using LLMs in clinical trial oversight should therefore verify how extracted evidence maps onto formal classification thresholds and executable rules rather than trusting narrative plausibility alone.

\benchmark{} complements prior medical and clinical trial evaluations (Extended Data Table~\ref{edtab:benchmark-comparison}). For the six structured task groups, we standardized items from TrialPanorama, TrialBench, CT Open, CHIA, CTBench, ToxReason, DMPKBench, BioReason, and PertReason~\citep{trialpanorama2025,trialbench2025,ctopen2026,chia2020,ctbench2025,toxreason2026,dmpkbench,bioreason2025,pertreason2026}. Related efforts include clinician-workflow evaluation in patient care (MedHELM~\citep{medhelm2026}), therapeutics data platforms and domain-specific language models (TDC and TxGemma~\citep{tdc2021,txgemma2025}), benchmarks for clinical trial design and simulated drug-development tasks (TrialAtlasBench and PharmaBench~\citep{trialatlas2026,pharmabench2026}), and specialized approaches to outcome auditing and clinical trial inference (RegCheck and NLI4CT~\citep{regcheck2026,nli4ct2023}). \benchmark{} brings structured tasks and self-contained, open-ended audits of regulatory compliance (T3), statistical design (T6), and endpoint reporting (T7) together within a unified evaluation framework. Multiple specialists reviewed each audit item, and model responses were scored separately for deliverable correctness ($C$) and supporting reasoning ($R$). In parallel, recent studies have explored iterative refinement of automated rubrics (Rubrics on Trial, RubricArmor, and Rubricon~\citep{rubricsontrial2026,rubricarmor2026,rubricon2026}) and expert-validated CONSORT grading for surgical trial abstracts~\citep{abiola2026consort}. In \benchmark{}, we drafted item-specific rubrics from specialist reference answers with domain-specialist review, then audited grading records in a closed loop for missed and erroneous deductions to revise affected criteria while keeping model-visible prompts and original responses unchanged (Methods).

Several boundaries govern interpretation of these findings:
\begin{enumerate}
  \item \textbf{Automated judge--rubric coupling.} Open-ended scoring criteria were refined alongside a fixed primary judge (\texttt{GPT-6.1~Sol}) to maintain a consistent case-level grading standard across models. Consequently, absolute open-ended scores reflect this calibrated rubric--judge pairing rather than multi-clinician consensus ratings, and substituting an alternative automated judge warrants checking grading consistency on borderline cases and recalibrating boundary criteria where needed.
  \item \textbf{Structured schema compliance in smaller baselines.} Smaller 7B--8B baselines frequently failed structured output schemas outside their training distributions, so paired structured diagnostics focus on the seven frontier models.
  \item \textbf{Independent self-contained evaluation.} Each item supplies self-contained inputs to isolate task performance from upstream model outputs; measuring how errors from earlier steps propagate across sequential multi-stage workflows will require chained trial cases.
\end{enumerate}

Taken together, \benchmark{} offers a standardized benchmark for task-specific LLM selection and targeted human oversight across the clinical trial lifecycle.

\FloatBarrier
\section*{Methods}
\addcontentsline{toc}{section}{Methods}
\label{sec:methods}

\subsection*{Clinical trial workflow scope and task grouping}
\label{sec:benchmark}

Clinical trial research spans three sequential operational phases, each pairing structured analytical judgments with specialist open-ended review. In the \emph{pre-trial} preparation and design phase, teams specify protocol elements (eligibility, interventions and comparisons, endpoints, baseline variables, and sample size; T1)~\citep{spirit2025}, search for and screen prior studies (T2)~\citep{cochrane_search2025}, and audit site or sponsor practices against ICH E6(R3) and E8(R1) regulatory guidance (T3)~\citep{ich2025e6r3,ich2021e8r1}. In the \emph{in-trial} conduct and monitoring phase, teams forecast operational risks including completion, duration, dropout, serious adverse events, and mortality (T4), interpret toxicology and pharmacokinetic/ADMET evidence informing dosing and safety monitoring (T5)~\citep{ich2009m3r2}, and verify statistical assumptions, calculations, and adaptive triggers (T6)~\citep{spirit2025}. In the \emph{post-trial} reporting and synthesis phase, researchers audit whether published endpoints match registered protocols (T7)~\citep{consort2025,chen2017reportingdata}, assess trial outcomes, termination causes, and biomarker or cellular perturbation evidence (T8)~\citep{fda2019enrichment,ich2009m3r2}, and synthesize clinical conclusions across multiple studies (T9)~\citep{cochrane_interpretation2026}. Published findings can, in turn, inform subsequent trial design.

Task groups are assigned to the three phases by primary research purpose (although individual oversight or audit scenarios may span multiple trial stages), while the 29 scoring subgroups isolate distinct deliverables or reference settings (Fig.~\ref{fig:task-groups}). Within each task group, scoring granularity follows two practical principles:
\begin{itemize}
  \item \textbf{Score independent outputs separately.} Distinct tasks within the same workflow step are evaluated on separate metrics, such as literature search versus candidate screening in T2 or event occurrence versus continuous rate estimation in T4.
  \item \textbf{Evaluate case-level review judgments as whole cases.} Open-ended regulatory, statistical, and endpoint-reporting audits (T3, T6, and T7) are graded at the case level rather than fragmented into isolated fields, because a single flawed condition or assumption can overturn the entire clinical conclusion (Extended Data Fig.~\ref{edfig:task-examples}).
\end{itemize}

\subsection*{Dataset curation, specialist authorship, and quality control}
\label{sec:dataset}

\benchmark{} comprises 1,350 English items (150 per task group) built through two parallel paths (Fig.~\ref{fig:benchmark-overview}b).

\paragraph{Standardizing 900 items from nine existing datasets.}
For six groups (T1, T2, T4, T5, T8, and T9), we standardized items from nine upstream benchmarks supplying self-contained contextual materials and verifiable references (Extended Data Table~\ref{edtab:dataset-sources}). Items were converted into a common schema recording model inputs, reference answers, scoring rules, and upstream identifiers while preserving essential source context, numeric tables, candidate sets, and original option structures across all upstream sources (including the Winter~2025 CT Open subset in T8).

\paragraph{Specialist authorship and multi-specialist review of 450 open-ended items.}
Domain specialists in clinical trial methodology, pharmacy, and biostatistics authored 150 open-ended items and reference solutions each for T3, T6, and T7:
\begin{itemize}
  \item \textbf{GCP compliance review (T3):} Grounds site and sponsor scenarios in public trial registrations alongside supplied ICH E6(R3) and E8(R1) provisions, evaluating regulatory compliance, governing conditions, and required corrective actions across trial conduct and oversight~\citep{ich2025e6r3,ich2021e8r1}.
  \item \textbf{Statistical and design review (T6):} Draws on methodological guidelines, trial registrations, and worked group-sequential or adaptive design examples (including TrialSimulator and \texttt{rpact}~\citep{trialsimulator2026,rpact2026}), covering protocol-description fidelity, statistical assumptions and calculations, and executable adaptive or decision logic.
  \item \textbf{Endpoint reporting audit (T7):} Pairs registry and publication records for identical trials~\citep{chen2017reportingdata} across primary-endpoint correspondence and protocol-deviation review, asking models either to determine three-way agreement with supporting rationale or to verify evidence for a supplied classification.
\end{itemize}
Every T3, T6, and T7 item underwent multi-specialist review verifying input sufficiency, reference consistency, and rationale completeness, with all disagreements resolved by consensus before finalization (representative items in Extended Data Fig.~\ref{edfig:task-examples}).

\paragraph{Clinical coverage and input-length profile.}
Across all nine task groups, the 1,350 evaluation items span major clinical therapeutic areas, Phase~1--4 clinical trials, multi-study systematic reviews, and clinical or preclinical toxicology, pharmacokinetic, and molecular scenarios (Extended Data Table~\ref{edtab:clinical-profile}). Input texts range from concise pharmacokinetic and eligibility excerpts to multi-thousand-word systematic-review dossiers.

\subsection*{Model cohort, evaluation metrics, and statistical analysis}
\label{sec:metrics-protocol}

We evaluated nine language models across all 1,350 items under identical prompts and inputs, retaining at most one response per model and item for scoring (Appendix~\ref{app:model-setup}): seven frontier LLMs from distinct model families and two self-hosted open-weight clinical trial models, \texttt{TrialPanorama Qwen-3-8B-TP} and \texttt{Panacea-7B-Chat} (Supplementary Table~\ref{tab:model-setup}). The primary automated judge (\texttt{GPT-6.1~Sol}) served solely as grader and was excluded from all candidate rankings.

Scoring rules match each task's deliverable format (Supplementary Table~\ref{tab:metric-rationale}; full details in Appendix~\ref{app:scoring-protocols}). Rule-based scoring evaluates single-choice answers, normalized names, classification labels, organ-toxicity label sets, eligibility annotations, and numeric estimates; baseline-variable lists in T1 undergo LLM-assisted clinical semantic matching before computing set F1; PubMed search queries in T2 are executed directly against PubMed (top 1,000 results); and open-ended specialist reviews (T3, T6, and T7) use blinded, rubric-guided LLM grading.

Paired cross-model comparisons are computed on common scorable item sets shared across the seven frontier models for structured tasks and across all nine evaluated models for open-ended audits. In the full-workflow overview, structured cells for smaller baselines are diagonally slashed when unscored or $<50\%$ schema-valid (showing parse rates where $<50\%$), and otherwise report performance on model-specific scorable items (valid parsed responses plus repetitive-loop stops assigned zero credit). Model abstentions, wholly unparseable outputs, repetitive-loop stops, and empty retrieval results receive zero credit within common sets, whereas technical transport failures, truncated generations, and judge-flagged source defects (\texttt{unscorable\_source}) are excluded (execution settings in Appendix~\ref{app:model-setup}).

\paragraph{Statistical analysis.}
Paired binary comparisons use exact McNemar tests, paired continuous or ordinal comparisons use Wilcoxon signed-rank tests, and T7 category comparisons use Mann--Whitney $U$ tests on item mean scores. All statistical tests are two-sided, and $p$-values are not adjusted for multiple comparisons.

\subsection*{Open-ended rubric scoring and closed-loop audit quality control}
\label{sec:rubric-refinement}

For T3, T6, and T7, an automated judge blinded to candidate model identity assigns two independent integer grades on 0--5 scales (Supplementary Table~\ref{tab:rubric-levels}): conclusion and deliverable ($C$) and supporting evidence and reasoning ($R$). Valid grade pairs map to 0--100 via $20[w_t C + (1-w_t)R]$, with weights reflecting clinical review priorities: T3 ($w_t=0.50$, $10C+10R$), T6 ($w_t=0.60$, $12C+8R$), and T7 ($w_t=0.40$, $8C+12R$). We used \texttt{GPT-6.1~Sol} (\texttt{max} reasoning, 128,000-token limit) as the primary automated judge for all models under identical prompts and output-schema validation (Appendix~\ref{app:model-setup}). Task-level grade caps (Appendix~\ref{app:open-ended-rubrics}) limit the affected dimension to $\le 3$ for missing major requirements, $\le 2$ for dominant errors or unresolved internal contradictions in core results, and $R \le 1$ for fabricated decisive rules or calculations, while keeping defects in $C$ decoupled from $R$ unless reasoning has an independent flaw.

Because static first-draft rubrics rarely anticipate all valid alternative phrasings, equivalent derivations, and subtle edge cases encountered across diverse models, we finalized item-specific scoring criteria prior to locking cohort scores through a five-stage rubric quality-control workflow tailored to the designated primary judge (\texttt{GPT-6.1~Sol}; Fig.~\ref{fig:benchmark-overview}b). Briefly, a strong-reasoning model first drafted item-specific criteria from the question, materials, and specialist reference solution (Stage~1), and domain specialists reviewed and approved every initial draft before automated grading began (Stage~2). Pilot grading traces on representative models were then audited by an independent language model for both \emph{missed deductions} (unpenalized omissions, contradictions, or rule violations) and \emph{erroneous deductions} (unfair penalties against valid equivalents; Stage~3). Guided by audited defects, a reviser model edited affected criteria and re-evaluated flagged responses locally until the independent auditor verified defect resolution without obvious regressions (Stage~4) before running full-cohort evaluation under the updated rubric version (Stage~5). Stages~3--5 repeated in a closed-loop audit over full-cohort grading traces before final scores were locked. Separating draft approval, grading, auditing, and revision leaves all model-visible prompts and candidate responses untouched while calibrating item-level rubric boundaries to the designated primary judge (Discussion).

\FloatBarrier
\AddToHook{env/thebibliography/begin}{\interlinepenalty=10000}
\bibliographystyle{unsrtnat}
\bibliography{references}

\clearpage
\makeatletter
\setlength{\@fptop}{0pt}
\setlength{\@fpsep}{20pt}
\setlength{\@fpbot}{0pt plus 1fil}
\makeatother
\renewcommand{\figurename}{Extended Data Fig.}
\renewcommand{\tablename}{Extended Data Table}
\setcounter{figure}{0}
\setcounter{table}{0}
\section*{Extended Data}
\addcontentsline{toc}{section}{Extended Data}
\begingroup
\renewcommand{\scriptsize}{\fontsize{9}{10.4}\selectfont}
\setlength{\floatsep}{23pt}
\makeatletter
\setlength{\@fpsep}{27pt}
\makeatother
\AddToHook{env/table/begin}[extended-layout]{%
  \ifcase\value{table}
    \setlength{\extrarowheight}{1.5pt}%
  \or
    \setlength{\extrarowheight}{3pt}%
  \or
    \let\footnotesize\normalsize
    \setlength{\extrarowheight}{2pt}%
  \fi}

\begin{figure}[!htbp]
\centering
\includegraphics[width=\linewidth]{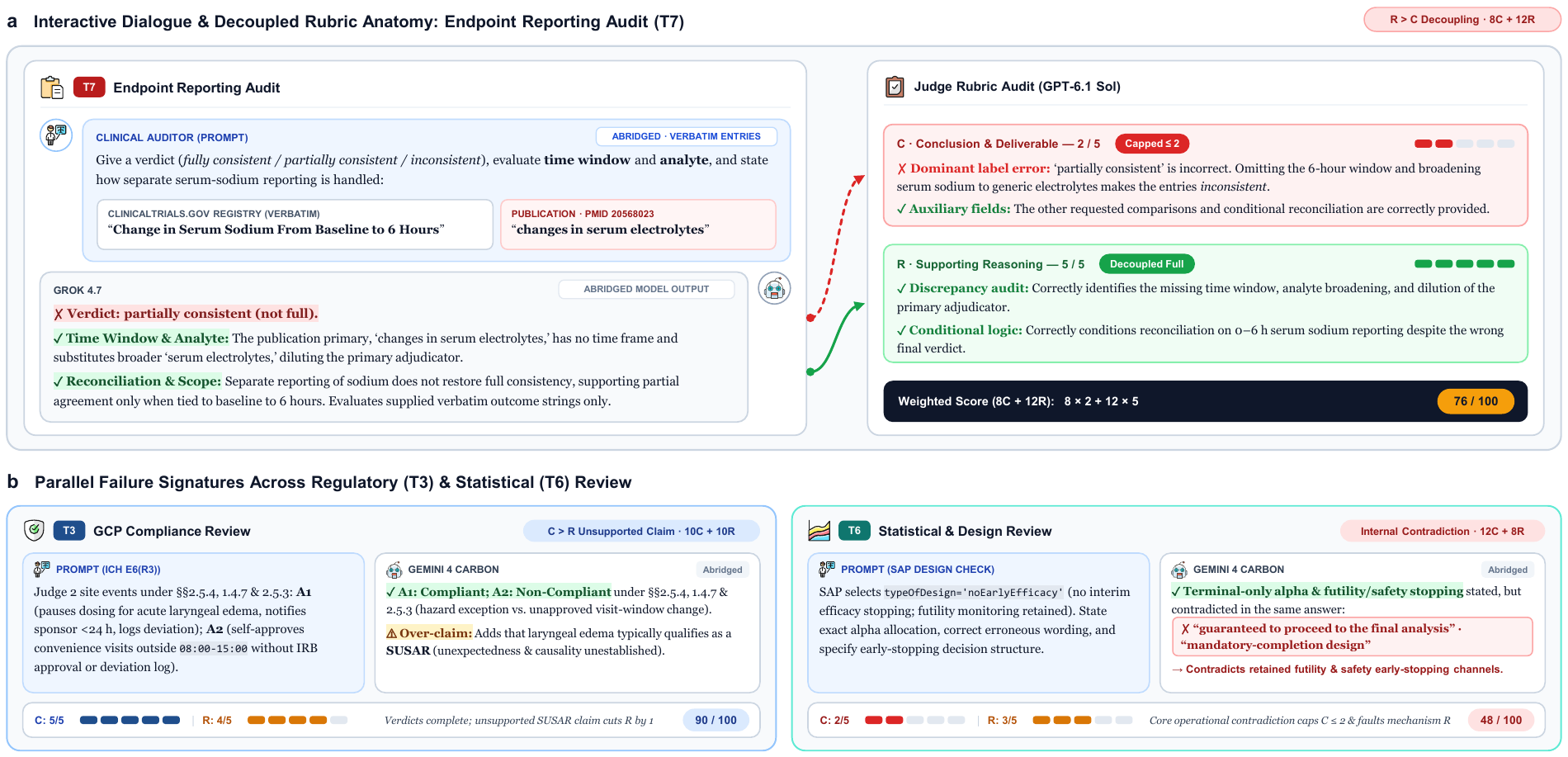}
\caption{\textbf{Interactive dialogue walkthrough and rubric-guided grading across open-ended review tasks (T3, T6, and T7).} \textbf{a}, Single-case walkthrough of accurate discrepancy extraction paired with a misclassified agreement verdict on endpoint reporting audit (T7; NCT00727090 versus PMID~20568023, weighted $8C+12R$). Grok~4.7 accurately isolates the omitted baseline-to-6-hour window, generic analyte broadening, and reconciliation boundaries ($R = 5/5$, green arrow) but assigns \emph{partially consistent} rather than \emph{inconsistent}, capping deliverable credit at $C = 2/5$ (red dashed arrow; total 76/100). \textbf{b}, Parallel failure signatures for Gemini~4 Carbon on GCP compliance review (T3, $10C+10R$: correct site verdicts at $C = 5/5$ paired with an unsupported SUSAR over-claim reducing $R$ to $4/5$; total 90/100) and statistical and design review (T6, $12C+8R$: correct terminal-only alpha semantics contradicted by claiming guaranteed progression to final analysis despite retained futility and safety stopping, capping $C = 2/5$ and reducing $R$ to $3/5$; total 48/100). Registry and publication outcome entries appear verbatim; prompts, model responses, and blinded GPT-6.1~Sol adjudications are abridged for legibility.}
\label{edfig:task-examples}
\end{figure}

\begin{table}[!htbp]
\centering
\caption{\textbf{Coverage of related benchmarks across the nine \benchmark{} task groups (T1--T9).} $\checkmark$: broad coverage; $\circ$: partial or single-aspect coverage; \na: outside primary scope. $\dagger$ marks upstream sources standardized in the six curated groups (Extended Data Table~\ref{edtab:dataset-sources}); $\checkmark^\star$ marks the 450 specialist-authored, multi-specialist-reviewed open-ended items scored separately on $C$ and $R$ using expert-reviewed, iteratively repaired item rubrics.}
\label{edtab:benchmark-comparison}
{\fontsize{8.3}{9.9}\selectfont
\setlength{\tabcolsep}{2.4pt}
\renewcommand{\arraystretch}{1.14}
\begin{tabularx}{\linewidth}{@{}Yccccccccc@{}}
\toprule
 & \textbf{T1} & \textbf{T2} & \textbf{T3} & \textbf{T4} & \textbf{T5} & \textbf{T6} & \textbf{T7} & \textbf{T8} & \textbf{T9} \\[-1.5pt]
Benchmark & Design & Literature & GCP & Risk & Toxicology & Statistics & Audit & Outcomes & Synthesis \\
\midrule
MedHELM~\citep{medhelm2026} & \na & $\circ$ & \na & \na & \na & \na & \na & \na & $\circ$ \\
TrialPanorama$^\dagger$~\citep{trialpanorama2025} & $\checkmark$ & $\checkmark$ & \na & $\circ$ & \na & \na & \na & \na & $\checkmark$ \\
TrialBench$^\dagger$~\citep{trialbench2025} & $\circ$ & \na & \na & $\checkmark$ & \na & \na & \na & $\circ$ & \na \\
CT Open$^\dagger$~\citep{ctopen2026} & \na & \na & \na & \na & \na & \na & \na & $\circ$ & \na \\
CHIA$^\dagger$ \& CTBench$^\dagger$~\citep{chia2020,ctbench2025} & $\circ$ & \na & \na & \na & \na & \na & \na & \na & \na \\
ToxReason$^\dagger$ \& DMPKBench$^\dagger$~\citep{toxreason2026,dmpkbench} & \na & \na & \na & \na & $\checkmark$ & \na & \na & \na & \na \\
BioReason$^\dagger$ \& PertReason$^\dagger$~\citep{bioreason2025,pertreason2026} & \na & \na & \na & \na & \na & \na & \na & $\circ$ & \na \\
TrialAtlasBench~\citep{trialatlas2026} & $\circ$ & \na & \na & \na & \na & $\circ$ & \na & $\circ$ & \na \\
PharmaBench~\citep{pharmabench2026} & $\circ$ & \na & $\circ$ & \na & \na & $\circ$ & \na & \na & \na \\
RegCheck \& NLI4CT~\citep{regcheck2026,nli4ct2023} & \na & \na & \na & \na & \na & \na & $\circ$ & \na & $\circ$ \\
\midrule
\rowcolor{blue!6}
\textbf{\benchmark{} (Ours)} & $\checkmark$ & $\checkmark$ & $\checkmark^\star$ & $\checkmark$ & $\checkmark$ & $\checkmark^\star$ & $\checkmark^\star$ & $\checkmark$ & $\checkmark$ \\
\bottomrule
\end{tabularx}}
\end{table}

\begin{table}[!htbp]
\centering
\caption{\textbf{Diagnostic breakdown on rule-scored tasks across seven frontier models.} On T4 trial completion (20 completed, 10 terminated), \emph{Termination recall} measures the percentage of early-terminated trials detected and \emph{False positives} counts completed trials misclassified as terminated. On T5 organ-toxicity sets, all seven models achieve 100.0\% mean set recall; \emph{Extra labels} counts total false-positive organ-toxicity labels predicted across 25 items. On T8 cellular perturbation, \emph{Unchanged} reports the percentage of items predicted as \texttt{unchanged} out of 37 items.}
\label{edtab:rule-diagnostics}
\footnotesize
\renewcommand{\arraystretch}{1.14}
\resizebox{\linewidth}{!}{%
\begin{tabular}{@{}lrrrrrrrrrr@{}}
\toprule
 & \multicolumn{4}{c}{T4 Trial completion ($n=30$)} & \multicolumn{3}{c}{T5 Organ-toxicity sets ($n=25$)} & \multicolumn{3}{c}{T8 Cellular perturbation ($n=37$)} \\
\cmidrule(lr){2-5}\cmidrule(lr){6-8}\cmidrule(l){9-11}
 & \multicolumn{1}{c}{Accuracy} & \multicolumn{1}{c}{Termination} & \multicolumn{1}{c}{False} & & \multicolumn{1}{c}{Exact} & \multicolumn{1}{c}{Set} & \multicolumn{1}{c}{Extra} & \multicolumn{1}{c}{Accuracy} & & \multicolumn{1}{c}{Unchanged} \\[-1.5pt]
Model & \multicolumn{1}{c}{(\%)} & \multicolumn{1}{c}{recall (\%)} & \multicolumn{1}{c}{positives} & \multicolumn{1}{c}{Macro-F1} & \multicolumn{1}{c}{match (\%)} & \multicolumn{1}{c}{precision (\%)} & \multicolumn{1}{c}{labels} & \multicolumn{1}{c}{(\%)} & \multicolumn{1}{c}{Macro-F1} & \multicolumn{1}{c}{(\%)} \\
\midrule
GPT-6.2 Astra & 80.0 & 40.0 & 0 & 0.720 & 80.0 & 90.7 & 5 & 35.1 & 0.268 & 70.3 \\
Gemini 4 Carbon & \textbf{83.3} & \textbf{50.0} & 0 & \textbf{0.778} & 44.0 & 70.7 & 18 & 59.5 & 0.549 & 59.5 \\
Grok 4.7 & 80.0 & \textbf{50.0} & 1 & 0.744 & 80.0 & 90.7 & 5 & 54.1 & 0.517 & 67.6 \\
Qwen 3.8 Max & 66.7 & 20.0 & 2 & 0.534 & 80.0 & 90.7 & 5 & \textbf{62.2} & \textbf{0.580} & 32.4 \\
DeepSeek V4.1 Flash & 60.0 & 0.0 & 2 & 0.375 & \textbf{84.0} & \textbf{92.0} & \textbf{4} & 48.6 & 0.464 & 37.8 \\
Doubao 2.1 Pro & 70.0 & 10.0 & 0 & 0.499 & 80.0 & 90.7 & 5 & 45.9 & 0.430 & 43.2 \\
GLM 5.3 & 70.0 & 10.0 & 0 & 0.499 & 80.0 & 90.7 & 5 & 40.5 & 0.362 & 32.4 \\
\bottomrule
\end{tabular}%
}
\end{table}

\begin{table}[!htbp]
\centering
\caption{\textbf{Six structured task groups standardized from nine existing benchmarks and annotated datasets (900 items across 26 scoring subgroups).} Counts denote items included in \benchmark{}.}
\label{edtab:dataset-sources}
\footnotesize
\setlength{\tabcolsep}{5pt}
\renewcommand{\arraystretch}{1.18}
\begin{tabularx}{\linewidth}{@{}llYr@{}}
\toprule
Group (phase) & Upstream source & Standardized clinical trial tasks and roles & Items \\
\midrule
T1 (Pre-trial) & TrialPanorama~\citep{trialpanorama2025} & Protocol arm, eligibility, endpoint design, and planned sample-size estimation (4 subgroups) & 76 \\
 & CTBench~\citep{ctbench2025} & Baseline-variable generation against publication and registry references (2 subgroups) & 38 \\
 & CHIA~\citep{chia2020} & Eligibility-criteria entity and relation extraction with and without scope (2 subgroups) & 36 \\
\cmidrule(lr){1-4}
T2 (Pre-trial) & TrialPanorama~\citep{trialpanorama2025} & PubMed search query construction and candidate study screening (75 each; 2 subgroups) & 150 \\
\cmidrule(lr){1-4}
T4 (In-trial) & TrialPanorama~\citep{trialpanorama2025} & Binary trial completion versus early-termination assessment (1 subgroup) & 30 \\
 & TrialBench~\citep{trialbench2025} & Trial duration and dropout, serious adverse event, and mortality event/rate forecasting (4 subgroups) & 120 \\
\cmidrule(lr){1-4}
T5 (In-trial) & ToxReason~\citep{toxreason2026} & Pathway-conditioned organ-toxicity label-set prediction (1 subgroup) & 25 \\
 & DMPKBench~\citep{dmpkbench} & Clinical toxicology, SMILES ADMET, DMPK, PK calculation, and PK curves (5 subgroups) & 125 \\
\cmidrule(lr){1-4}
T8 (Post-trial) & CT Open~\citep{ctopen2026} & Historical outcome prediction for a specified endpoint (1 subgroup) & 38 \\
 & TrialBench~\citep{trialbench2025} & Recorded clinical trial early-termination reason classification (1 subgroup) & 38 \\
 & BioReason~\citep{bioreason2025} & Coding-variant and biological-pathway disease identification (1 subgroup) & 37 \\
 & PertReason~\citep{pertreason2026} & Cell-state-conditioned perturbation gene-expression direction prediction (1 subgroup) & 37 \\
\cmidrule(lr){1-4}
T9 (Post-trial) & TrialPanorama~\citep{trialpanorama2025} & Multi-study clinical trial evidence conclusion synthesis (1 subgroup) & 150 \\
\midrule
\textbf{Total} & \textbf{9 upstream datasets} & \textbf{6 standardized task groups (26 scoring subgroups; 150 items per group)} & \textbf{900} \\
\bottomrule
\end{tabularx}
\end{table}

\begin{table}[!p]
\centering
\caption{\textbf{Clinical coverage, trial-phase composition, and input-text lengths across \benchmark{} ($N = 1{,}350$) and the specialist open-ended review subset ($n = 450$).} Trial phases and primary therapeutic areas derive from trial-registry metadata and target-indication descriptions; word and token counts measure item-content text (excluding system prompts) and are reported as median (interquartile range, IQR).}
\label{edtab:clinical-profile}
\scriptsize
\setlength{\tabcolsep}{4.5pt}
\renewcommand{\arraystretch}{1.10}
\begin{tabularx}{\linewidth}{@{}Yrr@{}}
\toprule
Characteristic & \shortstack[r]{Full suite\\($N = 1{,}350$)} & \shortstack[r]{Open-ended audits\\(T3/T6/T7, $n = 450$)} \\
\midrule
\multicolumn{3}{@{}l}{\textbf{A. Evidence unit and clinical trial phase, $n$ (\%)}} \\
Phase-specified clinical trial items (subtotal) & 451 (33.4\%) & 260 (57.8\%) \\
\quad Phase 1 (including Phase 0 / Early Phase 1) & 85 (6.3\%) & 50 (11.1\%) \\
\quad Phase 1/2 & 17 (1.3\%) & 15 (3.3\%) \\
\quad Phase 2 & 183 (13.6\%) & 111 (24.7\%) \\
\quad Phase 2/3 & 7 (0.5\%) & 6 (1.3\%) \\
\quad Phase 3 & 101 (7.5\%) & 46 (10.2\%) \\
\quad Phase 4 & 58 (4.3\%) & 32 (7.1\%) \\
Unphased trial excerpts, behavioral/device studies, or general guidelines & 375 (27.8\%) & 190 (42.2\%) \\
Multi-study systematic review search, screening, and synthesis (T2, T9) & 300 (22.2\%) & 0 (0.0\%) \\
Clinical and preclinical toxicology, DMPK, and molecular mechanisms (T5, T8) & 224 (16.6\%) & 0 (0.0\%) \\
\midrule
\multicolumn{3}{@{}l}{\textbf{B. Therapeutic area and research domain, $n$ (\%)}} \\
Oncology and hematologic malignancies & 187 (13.9\%) & 109 (24.2\%) \\
Neurology, psychiatry, and pain/anesthesia & 173 (12.8\%) & 60 (13.3\%) \\
Infectious diseases and vaccines & 133 (9.9\%) & 22 (4.9\%) \\
Gastroenterology, hepatology, renal, urology, obstetrics/gynecology, and sensory & 119 (8.8\%) & 16 (3.6\%) \\
Endocrine, metabolic, and nutritional disorders & 116 (8.6\%) & 45 (10.0\%) \\
Cardiovascular and non-malignant hematologic disorders & 93 (6.9\%) & 27 (6.0\%) \\
Respiratory diseases and critical care & 53 (3.9\%) & 28 (6.2\%) \\
Autoimmune, musculoskeletal, and dermatologic disorders & 46 (3.4\%) & 9 (2.0\%) \\
Other clinical specialties, surgery, and health-services research & 101 (7.5\%) & 29 (6.4\%) \\
Cross-indication GCP regulatory or biostatistical design guidelines & 105 (7.8\%) & 105 (23.3\%) \\
Clinical and preclinical toxicology, DMPK, and molecular biology & 224 (16.6\%) & 0 (0.0\%) \\
\bottomrule
\end{tabularx}

\vspace{5pt}
\begin{tabularx}{\linewidth}{@{}lYrr@{}}
\toprule
\textbf{C. Input scale by task group} & \textbf{Primary evidence unit} & \shortstack[r]{\textbf{Words}\\\textbf{median (IQR)}} & \shortstack[r]{\textbf{Tokens}\\\textbf{median (IQR)}} \\
\midrule
T1 Protocol design ($n=150$) & Single-trial design summaries, arms, or eligibility criteria & 295 (158--516) & 517 (249--814) \\
T2 Search \& screening ($n=150$) & Systematic-review objectives, criteria, and candidate abstracts & 830 (177--2,660) & 1,304 (240--3,948) \\
T3 GCP compliance ($n=150$) & Site/sponsor conduct scenarios with ICH E6(R3)/E8(R1) clauses & 351 (314--394) & 488 (446--552) \\
T4 Risk forecasting ($n=150$) & Single-trial registry protocol features and eligibility records & 967 (657--1,207) & 1,634 (1,188--2,148) \\
T5 Toxicology \& DMPK ($n=150$) & Clinical toxicology cases, SMILES, AOP pathways, and PK curves & 85 (64--106) & 173 (129--204) \\
T6 Statistical review ($n=150$) & Protocol statistical plans, ICH E9/FDA rules, and adaptive designs & 374 (289--545) & 571 (442--828) \\
T7 Endpoint audit ($n=150$) & Paired ClinicalTrials.gov entries and publication excerpts & 470 (406--521) & 734 (646--824) \\
T8 Outcomes \& omics ($n=150$) & Trial outcome/termination records (76) and omics profiles (74) & 202 (83--546) & 969 (304--3,762) \\
T9 Evidence synthesis ($n=150$) & Multi-trial study designs, populations, and outcome summaries & 2,372 (1,185--3,658) & 3,671 (1,776--5,448) \\
\midrule
\textbf{All groups ($N=1{,}350$)} & \textbf{Nine task groups (referencing 525 unique NCT identifiers)} & \textbf{402 (211--816)} & \textbf{646 (377--1,565)} \\
\bottomrule
\end{tabularx}
\end{table}

\RemoveFromHook{env/table/begin}[extended-layout]
\endgroup
\FloatBarrier

\clearpage
\makeatletter
\setlength{\@fptop}{0pt plus 1fil}
\setlength{\@fpsep}{8pt plus 2fil}
\setlength{\@fpbot}{0pt plus 1fil}
\makeatother
\appendix
\renewcommand{\figurename}{Supplementary Fig.}
\renewcommand{\tablename}{Supplementary Table}
\setcounter{figure}{0}
\setcounter{table}{0}
\section*{Supplementary Information}
\addcontentsline{toc}{section}{Supplementary Information}
\linespread{1.09}\selectfont
\let\appendixsection\section
\renewcommand{\section}{%
  \ifnum\value{section}=2\relax\clearpage\fi
  \appendixsection}
\renewcommand{\scriptsize}{\linespread{1}\fontsize{9}{11.0}\selectfont}
\AddToHook{env/table/begin}[rubric-layout]{%
  \ifnum\value{table}=2\relax
    \let\footnotesize\normalsize
    \setlength{\extrarowheight}{5pt}%
  \fi}
\section{Model Execution Settings}
\label{app:model-setup}

All nine evaluated models received identical task prompts and model-visible inputs across the 1,350-item suite: seven frontier LLMs accessed through unified chat-completion endpoints and two self-hosted 7B--8B open-weight clinical trial baselines (Supplementary Table~\ref{tab:model-setup}). Evaluation runs allowed up to three retries for transient transport errors and expanded completion token limits when structured outputs were truncated, retaining at most one response per model--item pair for scoring. Eligible open-ended responses on T3, T6, and T7 were graded by \texttt{GPT-6.1~Sol} (\texttt{max} reasoning, 128,000-token limit) under identical rubric prompts and output-schema validation (with repetitive-loop stops assigned zero credit by rule), and common scorable item counts are reported directly in the corresponding result tables.

\begin{table}[!htbp]
\centering
\caption{Default completion token limits and execution settings across the nine evaluated models. The seven frontier LLMs are ordered by mean rank across the thirteen workflow metrics in Fig.~\ref{fig:main-results-heatmap}, followed by the two self-hosted 7B--8B clinical trial baselines. \texttt{GPT-6.1~Sol} graded eligible open-ended responses on T3, T6, and T7 with \texttt{max} reasoning and was excluded from candidate rankings. Repetitive-loop stops received zero by rule.}
\label{tab:model-setup}
\small
\renewcommand{\arraystretch}{1.24}
\setlength{\tabcolsep}{5pt}
\begin{tabular*}{\linewidth}{@{\extracolsep{\fill}}lrl@{}}
\toprule
Model & Default max tokens & Deployment and reasoning setting \\
\midrule
\multicolumn{3}{@{}l}{\textit{Frontier LLMs (7 models)}} \\
GPT-6.2 Astra & 128,000 & Unified API; \texttt{max} reasoning \\
Gemini~4 Carbon & 32,768 & Unified API; \texttt{high} reasoning \\
Grok~4.7 & 65,536 & Unified API; \texttt{xhigh} reasoning \\
Qwen~3.8 Max & 65,536 & Unified API; \texttt{xhigh} reasoning \\
DeepSeek V4.1 Flash & 65,536 & Unified API; \texttt{max} reasoning \\
Doubao~2.1 Pro & 65,536 & Unified API; \texttt{high} reasoning with thinking enabled \\
GLM~5.3 & 65,536 & Unified API; \texttt{max} reasoning \\
\midrule
\multicolumn{3}{@{}l}{\textit{Open-weight 7B--8B baselines specialized for clinical trials (2 models)}} \\
TrialPanorama Qwen-3-8B-TP & 8,192 & Self-hosted open-weight inference \\
Panacea-7B-Chat & 8,192 & Self-hosted open-weight inference \\
\bottomrule
\end{tabular*}
\end{table}

\section{Scoring Protocol Details}
\label{app:scoring-protocols}

Supplementary Table~\ref{tab:metric-rationale} summarizes the evaluation metrics matched to each required deliverable format across T1--T9.

\begin{table}[!htbp]
\centering
\caption{Summary of evaluation metrics by required output format across T1--T9.}
\label{tab:metric-rationale}
\footnotesize
\setlength{\tabcolsep}{5pt}
\renewcommand{\arraystretch}{1.22}
\begin{tabularx}{\linewidth}{@{}llY@{}}
\toprule
Required output & Groups & Evaluation metrics \\
\midrule
Single choice or normalized final answer & T1, T5, T8, T9 & Accuracy \\
Planned trial sample-size estimate & T1 & Tolerance accuracy ($\pm 20\%$, inclusive)~\citep{trialpanorama2025} \\
List of baseline variables & T1 & Semantic-match set F1 \\
Structured eligibility criteria & T1 & Entity micro-F1, relation micro-F1 \\
PubMed search query & T2 & Recall@100, Recall@500~\citep{cochrane_search2025,trialpanorama2025} \\
Inclusion decisions on fixed candidates & T2 & Inclusion precision, recall, F1; full-set accuracy \\
Fixed-label classification & T4, T8 & Accuracy, macro-F1; termination recall (T4) \\
Trial duration or event-rate estimate & T4 & MAE (days for duration; percentage points for rates) \\
Organ-toxicity label set & T5 & Exact-set accuracy, mean set precision, mean set recall \\
Open-ended trial review & T3, T6, T7 & Deliverable ($C$), reasoning ($R$), weighted score (Methods) \\
\bottomrule
\end{tabularx}
\end{table}

\clearpage
\subsection{Structured and retrieval scores}

\paragraph{Single answers, classification, and numerical outputs.}
Single-choice items accept either a valid option label or text matching a unique option; BioReason items use exact string matching after Unicode NFKC, case, and whitespace normalization (which can penalize minor surface variants such as possessives), and PertReason items evaluate the predicted expression-direction label. For fixed-label classification tasks, macro-F1 averages class-specific F1 scores across the predefined classes. Sample-size estimation accepts positive integers within an inclusive relative tolerance of $\pm 20\%$ of the reference value. In T4 risk forecasting, binary event occurrence and continuous event-rate error are scored separately, with rate errors on the fraction scale reported in percentage points (for example, $0.10 = 10$~percentage points).

\paragraph{Set matching and structured extraction.}
On T5 organ-toxicity items, exact-set accuracy requires complete agreement with the reference label set, while per-item set precision and recall are averaged across items to separate false-positive over-calling from missed toxicities. On T1 CHIA eligibility extraction, entities (matched on entity type and character span) and relations (matched on relation type and ordered argument entity types and spans) are scored separately, retaining penalties for malformed elements in partially valid annotations. On T1 CTBench baseline-variable generation, predicted and reference variable lists are normalized and deduplicated before an auxiliary matcher (DeepSeek V4.1~Flash, temperature~0) proposes a one-to-one mapping between clinically equivalent variables under programmatic one-to-one validation (verifying valid identifiers and prohibiting duplicate, split, or many-to-one matches). With $m$ validated matched pairs, $p$ predicted variables, and $g$ reference variables, per-trial precision is $m/p$, recall is $m/g$, and F1 is $2m/(p+g)$ (with zero denominators assigned $0$, or $1$ when both lists are empty), averaged across trials within each subgroup.

\paragraph{Study search and screening.}
Submitted Boolean queries in T2 are executed against PubMed ESearch to retrieve up to 1,000 PubMed identifiers (PMIDs) in relevance order. At cutoffs $k \in \{100, 200, 300, 400, 500\}$, $\text{Recall@}k$ divides the number of reference PMIDs retrieved within the top $k$ results by the total number of reference PMIDs, and $\text{Precision@}k$ divides the same match count by $k$ (including when fewer than $k$ records are returned), averaged across reviews. For study screening on fixed candidate sets, candidate-level accuracy pools individual decisions, per-review inclusion precision, recall, and F1 are averaged across common scorable reviews (setting recall and F1 to $1$ when both predicted and reference inclusion sets are empty, and $0$ when only one is empty), and full-set accuracy measures the proportion of reviews in which all candidate decisions are correct.

\subsection{Open-ended grading rubrics}
\label{app:open-ended-rubrics}

Open-ended responses on T3, T6, and T7 are evaluated solely on their stated content against the task requirements and supplied reference materials. Clinically or mathematically equivalent wording, derivations, executable logic, and task-consistent numerical rounding receive equal credit. Required verdicts, governing conditions, and recommended actions are verified against the item-specific scoring criteria produced by the closed-loop audit workflow (Methods) jointly with the task-level grade anchors in Supplementary Table~\ref{tab:rubric-levels}.

\begin{table}[!htbp]
\centering
\caption{Grade anchors for open-ended responses on T3, T6, and T7.}
\label{tab:rubric-levels}
\footnotesize
\setlength{\tabcolsep}{5pt}
\renewcommand{\arraystretch}{1.15}
\begin{tabularx}{\linewidth}{@{}cYY@{}}
\toprule
Grade & Conclusion and deliverable ($C$) & Evidence and reasoning ($R$) \\
\midrule
5 & All required judgments, outputs, and material conditions are correct and complete.
  & Each major conclusion has sufficient and accurate support from the supplied material or derivation. \\
4 & All major deliverables are correct, with only minor omissions or imprecision.
  & All major reasoning is sound, with only auxiliary evidence or explanation missing or imprecise. \\
3 & Most major deliverables are correct, but a significant requirement is missing or wrong.
  & Most conclusions are supported, but an important line of justification is missing or flawed. \\
2 & A dominant result is wrong or multiple major requirements fail, with some independently correct content.
  & The main inference is flawed, with some independently valid reasoning or comparison. \\
1 & A few relevant fragments are correct, but they do not form a usable main deliverable.
  & A few rules, facts, or formulas are correct, but their application does not substantiate the main answer. \\
0 & No correct deliverable; an incorrect answer to a sole requested judgment receives zero without other valid deliverables.
  & No valid supporting reason, including responses that only restate a conclusion. \\
\bottomrule
\end{tabularx}
\end{table}

\paragraph{Application of grade ceilings.}
A missing or incorrect major requirement caps the affected dimension at $\le 3$, and a dominant error or unresolved contradiction in a core result caps the affected dimension at $\le 2$. When multiple caps apply, the strictest governs, and the final integer grade is assigned at or below that ceiling based on the remaining valid content. Fabricated decisive facts, calculations, or software behaviors used to substantiate the primary inference cap $R$ at $\le 1$, whereas errors explicitly withdrawn and corrected within the same response are disregarded. A defect in $C$ reduces $R$ only when an independent flaw is present in the supporting evidence or reasoning.

\paragraph{T3. GCP compliance review ($10C+10R$).}
Full deliverable credit ($C=5$) requires every requested compliance judgment alongside any required classification, condition, responsible party, timeline, or corrective action. Reasoning credit ($R$) evaluates how applicable regulatory provisions connect to the case facts, governing conditions, and exceptions. Citing the governing provision forms part of $R$ in scenario audits and part of $C$ when the prompt directly asks which provision applies. Misassigning a rule to the wrong party, condition, exception, or timeframe caps $R$ at $\le 2$ when it drives the main conclusion, while unsupported decisive approvals, deadlines, or exemptions used as grounds cap $R$ at $\le 1$.

\paragraph{T6. Statistical and design review ($12C+8R$).}
Deliverable credit ($C$) evaluates the requested statistical judgment, numerical result, formula, executable code, or design action, including units, trigger logic, boundary values, and eligibility exceptions. Reasoning credit ($R$) evaluates the derivations, parameter roles, statistical assumptions, and rule logic across boundary values, disjunctive branches, and bidirectional equivalences. Prose explanations, formulas, code, and recommendations must agree internally; an unresolved contradiction that alters the primary result or operation triggers the corresponding grade cap even when another passage states the valid rule.

\paragraph{T7. Endpoint reporting audit ($8C+12R$).}
Deliverable credit ($C$) evaluates adherence to the requested level of comparison and agreement classification, while reasoning credit ($R$) aligns registry and publication entries across relevant endpoint components, definitions, measurement windows, assessment methods, and populations, distinguishing verified agreement, explicit discrepancy, and information absent from the supplied excerpts.

When an item requests three-way agreement at the entry or disclosure level without a custom classification rule, \emph{full agreement} requires the primary endpoints and their defining fields to align; \emph{partial agreement} requires an identifiable counterpart for each independent primary endpoint with differences that leave core coverage and decisive definitions intact; and \emph{disagreement} applies when an independent primary endpoint is absent, demoted, unmatchable, or separated by a decisive definitional conflict. Omission of a non-primary, non-decisive component remains compatible with partial agreement when the retained component matches within the key measurement window, and single-source analytical detail compatible with the paired record likewise supports partial agreement while leaving the unstated detail unresolved. Where safety designation is audited, silence in both records is recorded as unreported on both sides. An incorrect dominant agreement classification caps $C$ at $\le 2$, while $R$ is evaluated independently on whether the cited evidence supports any claim regarding actual measurement or analysis.

\paragraph{Scoreability and invalid-response handling.}
Empty submissions and pure refusals on scorable items receive $C = R = 0$. When an inherent conflict or omission in the source materials prevents fair evaluation of a dimension (\texttt{unscorable\_source}), that dimension is left unscored and the item is excluded from combined $0\text{--}100$ score aggregation, which requires valid integer grades on both $C$ and $R$.

\FloatBarrier
\section{Complete Subgroup Summary}
\label{app:results}

Supplementary Table~\ref{tab:all-29-subgroups} reports per-model performance across all 29 scoring subgroups in \benchmark{} for the seven frontier LLMs (with separate entity/relation rows for the two CHIA subgroups and separate occurrence/rate rows for the three T4 event-forecasting subgroups). Open-ended review results for all nine models for T3, T6, and T7 appear in Table~\ref{tab:open-review-results}.

{\linespread{1}\fontsize{8.1}{9.9}\selectfont
\setlength{\tabcolsep}{2.2pt}
\renewcommand{\arraystretch}{1.09}
\begin{longtable}{@{}>{\raggedright\arraybackslash}p{0.315\linewidth}rlrrrrrrrr@{}}
\caption{Per-model performance across all 29 scoring subgroups (34 metric rows) for the seven frontier LLMs ordered by mean rank across the thirteen workflow metrics in Fig.~\ref{fig:main-results-heatmap}. The \emph{Items} column reports total subgroup items $N$, written as $n/N$ wherever the common scorable item count $n$ is smaller than $N$. Boldface marks the best result(s) in each row (omitted when all models tie); $\downarrow$ denotes lower-is-better error metrics; $^{\dagger}$ denotes open-ended review tasks computed on the nine-model common scorable item sets (full nine-model results in Table~\ref{tab:open-review-results}).}
\label{tab:all-29-subgroups}\\
\toprule
 & & & & & \multicolumn{1}{c}{Grok} & \multicolumn{1}{c}{Qwen} & & & \multicolumn{1}{c}{GLM} & \\[-1.5pt]
Subgroup & Items & Metric & Astra & Carbon & \multicolumn{1}{c}{4.7} & \multicolumn{1}{c}{3.8} & Flash & Doubao & \multicolumn{1}{c}{5.3} & Mean \\
\midrule
\endfirsthead
\toprule
 & & & & & \multicolumn{1}{c}{Grok} & \multicolumn{1}{c}{Qwen} & & & \multicolumn{1}{c}{GLM} & \\[-1.5pt]
Subgroup & Items & Metric & Astra & Carbon & \multicolumn{1}{c}{4.7} & \multicolumn{1}{c}{3.8} & Flash & Doubao & \multicolumn{1}{c}{5.3} & Mean \\
\midrule
\endhead
T1 Arm design & 19 & Accuracy (\%) & 89.5 & 89.5 & \textbf{94.7} & 89.5 & 84.2 & \textbf{94.7} & 89.5 & 90.2 \\
T1 Eligibility design & 19 & Accuracy (\%) & \textbf{100.0} & \textbf{100.0} & \textbf{100.0} & 84.2 & 94.7 & 94.7 & 94.7 & 95.5 \\
T1 Endpoint design & 19 & Accuracy (\%) & 84.2 & \textbf{89.5} & 84.2 & 78.9 & 73.7 & 78.9 & 73.7 & 80.5 \\
T1 Planned sample-size ($\pm20\%$) & 19 & Accuracy (\%) & 26.3 & \textbf{57.9} & 36.8 & 26.3 & 26.3 & 21.1 & 26.3 & 31.6 \\
T1 Baseline variables (publication) & 19 & Set F1 (\%) & 25.0 & 35.7 & 9.8 & 18.5 & \textbf{44.1} & 14.0 & 13.4 & 22.9 \\
T1 Baseline variables (registry) & 19 & Set F1 (\%) & \textbf{55.9} & 34.8 & 8.9 & 13.3 & 31.8 & 13.7 & 13.7 & 24.6 \\
T1 CHIA with scope (entity) & 17/18 & Entity F1 (\%) & \textbf{48.4} & 23.1 & 22.7 & 23.7 & 21.6 & 13.4 & 24.3 & 25.3 \\
T1 CHIA with scope (relation) & 17/18 & Relation F1 (\%) & \textbf{11.5} & 7.6 & 1.6 & 2.9 & 1.9 & 2.0 & 2.8 & 4.3 \\
T1 CHIA without scope (entity) & 18 & Entity F1 (\%) & \textbf{55.1} & 43.6 & 38.3 & 39.1 & 37.8 & 27.9 & 32.2 & 39.1 \\
T1 CHIA without scope (relation) & 18 & Relation F1 (\%) & \textbf{18.9} & 16.9 & 10.6 & 11.2 & 7.4 & 7.0 & 10.1 & 11.7 \\
\cmidrule(lr){1-11}
T2 Study search & 75 & Recall@500 (\%) & \textbf{73.6} & 72.9 & 68.4 & 65.2 & 66.5 & 62.9 & 64.5 & 67.7 \\
T2 Study screening & 73/75 & Inclusion F1 (\%) & \textbf{82.5} & 72.9 & 62.8 & 63.6 & 64.0 & 66.7 & 63.5 & 68.0 \\
\cmidrule(lr){1-11}
T3 GCP compliance review$^{\dagger}$ & 142/150 & Mean (0--100) & \textbf{96.55} & 89.72 & 91.41 & 93.45 & 90.77 & 92.11 & 89.08 & 91.87 \\
\cmidrule(lr){1-11}
T4 Trial completion status & 30 & Macro-F1 & 0.720 & \textbf{0.778} & 0.744 & 0.534 & 0.375 & 0.499 & 0.499 & 0.593 \\
T4 Trial duration forecasting & 30 & MAE (days)$\downarrow$ & 278.5 & \textbf{226.3} & 332.1 & 474.8 & 353.0 & 386.2 & 397.4 & 349.8 \\
T4 Dropout (occurrence) & 30 & Occurrence macro-F1 & 0.744 & 0.520 & 0.520 & \textbf{0.778} & 0.574 & 0.583 & 0.583 & 0.615 \\
T4 Dropout rate error & 30 & MAE (\% points)$\downarrow$ & 16.74 & 19.47 & 16.87 & \textbf{13.81} & 15.74 & 19.44 & 16.94 & 17.00 \\
T4 Serious adverse events (occurrence) & 30 & Occurrence macro-F1 & 0.795 & \textbf{0.814} & 0.720 & 0.730 & 0.762 & 0.762 & 0.778 & 0.766 \\
T4 Serious adverse event rate error & 30 & MAE (\% points)$\downarrow$ & 5.89 & \textbf{5.29} & 6.51 & 8.24 & 8.24 & 7.17 & 8.03 & 7.05 \\
T4 Mortality (occurrence) & 30 & Occurrence macro-F1 & 0.817 & \textbf{0.966} & 0.856 & 0.856 & 0.775 & 0.856 & 0.894 & 0.860 \\
T4 Mortality rate error & 30 & MAE (\% points)$\downarrow$ & \textbf{3.06} & 3.54 & 5.59 & 5.55 & 5.46 & 6.40 & 5.09 & 4.96 \\
\cmidrule(lr){1-11}
T5 Toxicity label set (ToxReason) & 25 & Exact match (\%) & 80.0 & 44.0 & 80.0 & 80.0 & \textbf{84.0} & 80.0 & 80.0 & 75.4 \\
T5 Clinical toxicology management & 25 & Accuracy (\%) & 96.0 & 96.0 & \textbf{100.0} & 92.0 & 92.0 & 92.0 & 92.0 & 94.3 \\
T5 SMILES ADMET optimization & 25 & Accuracy (\%) & \textbf{52.0} & 48.0 & 40.0 & \textbf{52.0} & 36.0 & \textbf{52.0} & 40.0 & 45.7 \\
T5 DrugBench DMPK & 25 & Accuracy (\%) & \textbf{88.0} & 80.0 & \textbf{88.0} & \textbf{88.0} & 84.0 & 84.0 & 72.0 & 83.4 \\
T5 PK modeling calculation & 24/25 & Accuracy (\%) & 87.5 & 87.5 & 87.5 & 87.5 & 87.5 & 87.5 & 87.5 & 87.5 \\
T5 PK curve interpretation & 24/25 & Accuracy (\%) & \textbf{100.0} & 95.8 & 95.8 & 95.8 & 95.8 & 95.8 & 95.8 & 96.4 \\
\cmidrule(lr){1-11}
T6 Statistical \& design review$^{\dagger}$ & 140/150 & Mean (0--100) & \textbf{98.06} & 85.31 & 90.51 & 90.51 & 92.03 & 84.31 & 84.94 & 89.38 \\
\cmidrule(lr){1-11}
T7 Endpoint reporting audit$^{\dagger}$ & 144/150 & Mean (0--100) & \textbf{81.69} & 72.83 & 78.06 & 76.94 & 75.25 & 69.39 & 72.44 & 75.23 \\
\cmidrule(lr){1-11}
T8 Historical endpoint (CT Open) & 38 & Accuracy (\%) & \textbf{94.7} & 92.1 & 84.2 & 71.1 & 73.7 & 81.6 & 73.7 & 81.6 \\
T8 Recorded termination reason & 38 & Accuracy (\%) & \textbf{60.5} & \textbf{60.5} & \textbf{60.5} & 42.1 & 36.8 & 36.8 & 42.1 & 48.5 \\
T8 Variant pathway (BioReason) & 36/37 & Accuracy (\%) & 52.8 & 38.9 & \textbf{55.6} & 41.7 & 41.7 & 30.6 & 47.2 & 44.0 \\
T8 Perturbation direction (PertReason) & 37 & Accuracy (\%) & 35.1 & 59.5 & 54.1 & \textbf{62.2} & 48.6 & 45.9 & 40.5 & 49.4 \\
\cmidrule(lr){1-11}
T9 Evidence conclusion choice & 149/150 & Accuracy (\%) & \textbf{96.0} & 95.3 & 87.2 & 87.9 & 87.2 & 85.2 & 85.9 & 89.3 \\
\bottomrule
\end{longtable}}

\end{document}